\documentclass{article}

\usepackage[preprint]{neurips_2026}
\usepackage[utf8]{inputenc}
\usepackage[T1]{fontenc}
\usepackage{graphicx}
\usepackage{amsmath}
\usepackage{amssymb}
\usepackage{amsfonts}
\usepackage{booktabs}
\usepackage{multirow}
\usepackage{array}
\usepackage{enumitem}
\usepackage{microtype}
\usepackage{xcolor}
\usepackage{url}
\usepackage{xspace}
\usepackage{fancyhdr}
\usepackage{algorithm}
\usepackage{algpseudocode}
\usepackage{hyperref}
\newcolumntype{L}[1]{>{\raggedright\arraybackslash}p{#1}}

\hypersetup{
    colorlinks=true,
    citecolor=blue!60!black,
    urlcolor=blue!60!black,
    linkcolor=blue!60!black
}

\newcommand{\githubicon}{\raisebox{-1.5pt}{\includegraphics[height=1.05em]{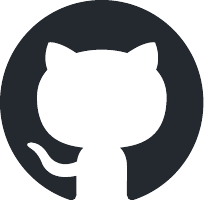}}}
\newcommand{\hficon}{\raisebox{-1.5pt}{\includegraphics[height=1.05em]{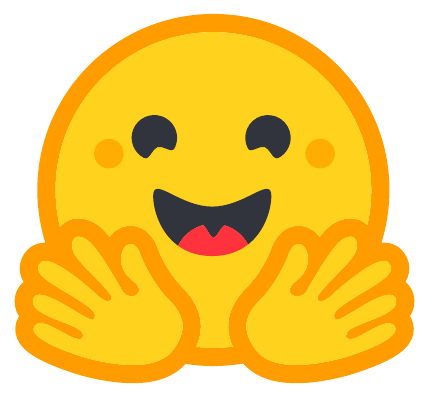}}}
\newcommand{\base}{\theta_{0}}
\newcommand{\mphi}{\phi}
\newcommand{\decision}{\mathcal{A}}

\title{\textbf{Beyond Reweighting: Architectural Post-Training for Reasoning LLMs}}

\author{%
BoHao Chen\\
Independent Researcher\\
\texttt{chenbh.cs@gmail.com}\\[0.6em]
\githubicon\;\href{https://github.com/bhaochen/apt}{\texttt{github.com/bhaochen/apt}}\\
\hficon\;\href{https://huggingface.co/bhaochen/apt}{\texttt{huggingface.co/bhaochen/apt}}\\
}

\fancypagestyle{firstpage}{%
  \fancyhf{}%
  \fancyhead[R]{}%
}

\begin{document}
\maketitle
\thispagestyle{firstpage}

\begin{abstract}
Adaptation of reasoning language models is dominated by data-driven post-training: \emph{parameter reweighting} tunes the values of existing parameters and \emph{harness adaptation} tunes the surrounding scaffold, but neither changes what the model computes. We propose \textbf{Architectural Post-Training (APT)}, a post-training paradigm whose primary free variable is the architecture rather than the data: APT rewires the pretrained computation graph in place, freezes the backbone, and trains only the inserted modules, preserving the world knowledge and behavioral conventions acquired during pretraining and post-training while costing orders of magnitude less data and compute than training a new architecture from scratch. We validate the paradigm on two model families that are otherwise trained from scratch. Attaching a \textbf{decision head} to a long-context reasoning model turns it into an \textbf{instant decision model} that emits explicit probabilities over a small action set in a single step, replacing verbose chain-of-thought generation with committed decisions. Splitting the Transformer into three stages and iterating a frozen \textbf{middle core} a variable number of times turns it into a \textbf{looped reasoner}, trading explicit chain-of-thought tokens for latent computation. These instantiations are evidence, not the definition; their training-free counterparts---readouts for decisions, damped-iteration depth for recursion---separate what the frozen graph provides from what the inserted modules must learn. Each conversion runs in two stages---a \emph{free-train} stage that builds a zero-training operator on the rewired graph, and a \emph{train} stage that optimizes only the inserted modules on top of it---and the measurements distill into six design rules that both instantiations obey. We separate the loosely related work that circulates under the ``System~One model'' and ``Recursive Language model'' labels, formulate APT as constrained adaptation of new modules, specify an evaluation protocol on a public leaderboard and on SWE-bench Verified in both wall-clock time and token consumption, and provide a reference implementation.
\end{abstract}

\section{Introduction}

\textbf{Two families of adaptation, one fixed graph.} The dominant recipe for specializing a language model is \emph{parameter reweighting}: supervised fine-tuning minimizes a token-level likelihood on curated traces, and reinforcement learning sharpens behaviors that already receive reward. A second, complementary family adapts the \emph{harness} around a fixed model, evolving the system prompt, tool registry, skills, exemplars, and workspace that condition its behavior. These families are not alternatives---recent work co-adapts policy weights and the harness and treats neither loop as a substitute for the other \citep{chen2026dualloopagentspecializationcoadapting}---but they share a structural boundary: reweighting changes the values of existing parameters and harness adaptation changes what the model is shown, and neither changes what the model computes. A reasoning model adapted this way is still a reasoning model; what changes is whether its chain is more rigorous, more concise, or better aligned, and whether its final answer is more often correct. Its functional repertoire---the kind of computation its graph can express---is unchanged.

\textbf{Why not train the new architecture directly?} The obvious alternative is to obtain a model whose architecture already matches the desired function. Looped and recurrent-depth reasoners embed recurrence in pretraining and must be trained at scale for that recurrence to help \citep{zhu2025scaling,geiping2025scaling,fishman2026dory,thinkingmachines2026inkling2mini,gomez2026openmythos}, and dedicated small decision models such as Kev and Von train a new encoder or decoder for the task \citep{palmer2026kev,panisa2026von}. The cost is severe: the Nanbeige report shows that even a conventional architecture reaches its limit only with tens of trillions of tokens and careful data scheduling \citep{nanbeige2025nanbeige4}. Thorough pretraining and post-training of a novel architecture therefore consume massive data and compute, which is precisely what most practitioners cannot afford.

\begin{figure}[t]
\centering
\includegraphics[width=\linewidth]{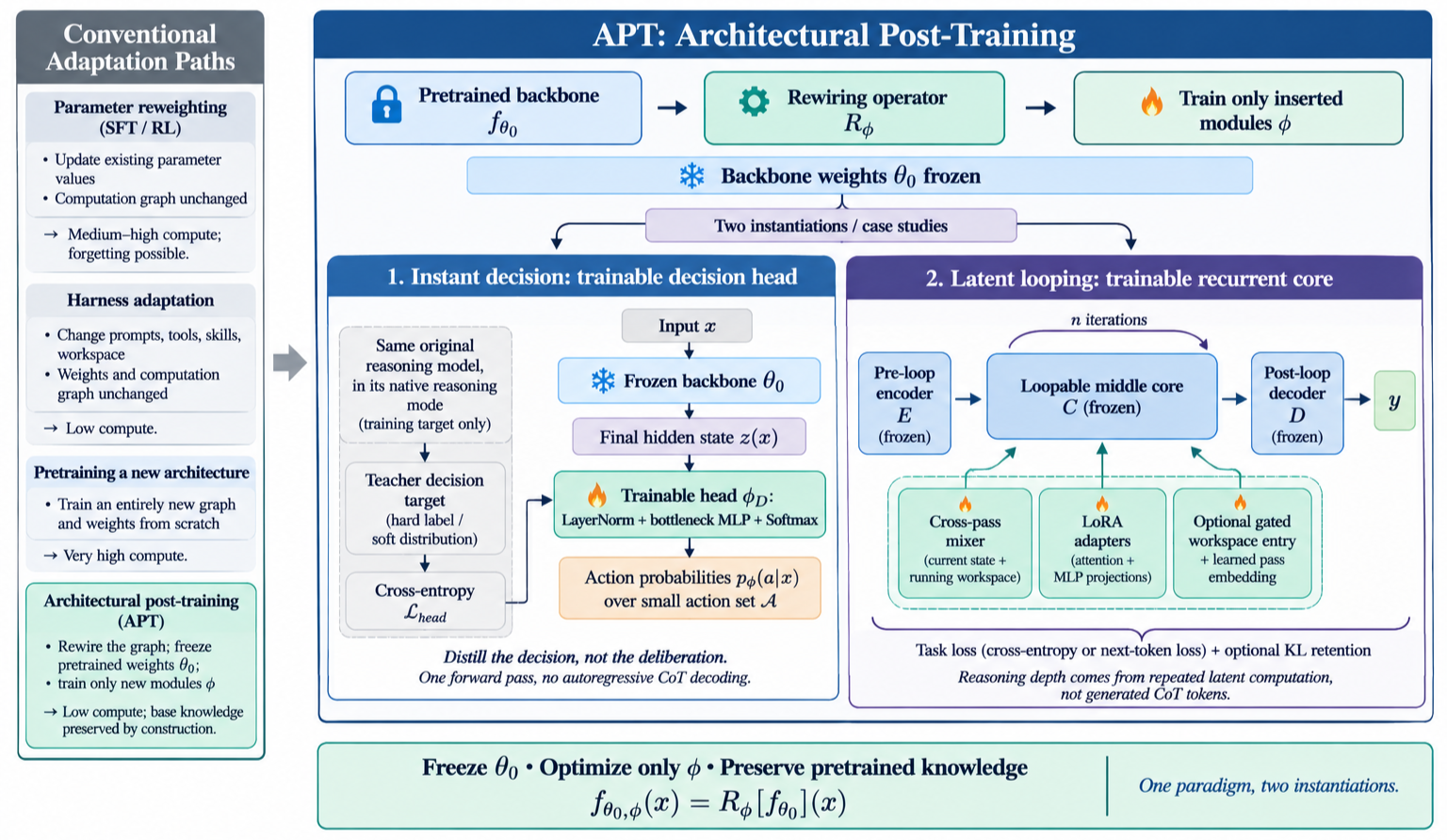}
\caption{Architectural post-training at a glance. APT rewires a pretrained backbone in place, freezes its weights $\base$, and trains only the inserted modules $\mphi$ (top). The conventional paths at left change parameter values or context without changing the computation graph. Two instantiations: a trainable decision head that reads the final hidden state of the frozen backbone and emits action probabilities in one pass (bottom left), and a trainable recurrent core that iterates a frozen loopable middle core in latent space rather than generating chain-of-thought tokens (bottom right).}
\label{fig:apt-overview}
\end{figure}

\textbf{The Architectural Post-Training paradigm.} We propose \textbf{Architectural Post-Training (APT)}, a paradigm for post-training whose primary free variable is the architecture rather than the data. Where data-driven post-training optimizes the values of existing parameters on a fixed graph, APT designs a new graph and trains the newly added modules, leaving the pretrained backbone frozen. The mechanism is \emph{rewiring}: the pretrained computation graph is altered in place and the inserted modules are the only trainable parameters. Concretely, keep the pretrained weights $\base$ frozen, modify the model's computation graph through a rewiring operator $\mathcal{R}_{\mphi}$, introduce new weight modules $\mphi$, and train only $\mphi$ on the target behavior. Because the backbone is unchanged, the world knowledge and the behavioral norms acquired during pretraining and reinforcement-learning post-training are retained by construction. Because only the new modules are optimized, the data and compute required are a small fraction of a pretraining run. The intervention is surgical: it changes the \emph{function} of the model rather than nudging the numbers of an existing one. The two conversions developed below are evidence for the paradigm, not its definition; APT applies to any new module that changes the computation graph. Figure~\ref{fig:apt-overview} summarizes the paradigm and both instantiations.

\textbf{Two instantiations as evidence.} We test the paradigm on two directions that correspond to the two most consequential alternatives to explicit chain-of-thought reasoning. They differ deliberately in architecture, so that support for both is evidence that the paradigm is not tied to a single module design.
\begin{enumerate}[leftmargin=1.4em,itemsep=0.1em,topsep=0.2em]
    \item \textbf{Instant decision.} Instead of producing a long deliberation and then an answer, the model emits an explicit probability distribution over a small set of decisions in a single step. Deliberation, if any, is confined to a single frozen forward pass; the newly added head turns hidden states into explicit action probabilities.
    \item \textbf{Latent looping.} Instead of spending tokens on an explicit chain of thought, the model divides the Transformer into a pre-loop stage, a loopable middle core, and a post-loop stage, and applies the middle core a variable number of times. Reasoning depth becomes a repetition count rather than a token count.
\end{enumerate}
These two directions are not merely architectural curiosities: they correspond to the System~One and recursive-reasoning narratives that have recently attracted broad attention, but they are usually pursued by training a new model from scratch. We use them as case studies to ask whether the paradigm can obtain them from an existing model.

\textbf{The current landscape is fragmented.} Before presenting the method we must separate several implementations that are routinely conflated. ``Jev'' names a class of fast decision models produced by TypeSafe AI \citep{almeida2026jev}, with open variants including AnyJev \citep{zhang2026anyjev}, Kev \citep{palmer2026kev}, Von \citep{panisa2026von}, and TypeLLM \citep{typellm2026}; these differ sharply in size, modality, and intended use. ``Recursive language model'' (RLM) names a family of agent-level systems \citep{brainqub3_2026_rlm,zhang2026recursivelanguagemodels,karten2026prime,hicaru2026rlmpi} as well as a family of architecture-level reconstructions \citep{gomez2026openmythos,opencoven2026openfable}. The first is a harness pattern; only the second changes the model's computation, which is the object of architectural post-training. Section~\ref{sec:related} untangles these terms, because the contribution of this paper only becomes clear once they are separated.

\textbf{Contributions.} Our primary contribution is a paradigm for post-training; the two model conversions are case studies that test it.
\begin{itemize}[leftmargin=1.2em,itemsep=0.15em,topsep=0.2em]
    \item We propose \textbf{Architectural Post-Training (APT)}, a post-training paradigm that replaces data-driven optimization of existing parameters with architecture design plus training of newly added modules on a frozen backbone. We separate it from parameter reweighting and harness adaptation, which are complementary to each other but both leave the computation graph unchanged, and we characterize it formally as constrained adaptation of new modules.
    \item As evidence for the paradigm, we instantiate it as a System~One decision conversion: a new head maps frozen hidden states to explicit action probabilities, so that a reasoning model can make instant decisions without emitting a long chain of thought.
    \item As further evidence, we instantiate it as a looped conversion: the Transformer is split into three stages, the middle core is repeated a variable number of times, and only loop-side modules are trained, replacing explicit chain-of-thought tokens with latent computation. A training-free depth baseline---naive re-application versus a damped-Euler update of the frozen core---isolates what the graph edit alone provides and what the loop-side modules must learn.
    \item We organize the Jev and RLM literatures into a taxonomy that separates decision-model variants, agent-level recursion, and architecture-level recurrence, and we position each against our method.
    \item We specify an evaluation protocol that measures an instant-decision conversion on a public leaderboard and a looped conversion against the original model on SWE-bench Verified in both wall-clock time and token usage, and we provide a reference implementation of both conversions.
\end{itemize}

\section{Related Work}
\label{sec:related}

\paragraph{Parameter reweighting and its limits.} \citet{chen2025retaining} show that reinforcement-learning post-training forgets substantially less than supervised fine-tuning, and trace the difference to the use of on-policy data. This is an important result, but it concerns how much of an existing capability is preserved, not whether a new capability is added. Parameter-efficient methods such as LoRA \citep{hu2021lora} reduce the cost of updating a model, yet they still operate on the same computational graph: a low-rank delta changes numerical values, not the sequence of operations. These methods adjust the weights of an existing function but cannot add one: none of them attaches a decision head or introduces recurrence, which is why they cannot turn a deliberative reasoning model into a genuinely different kind of reasoner.

\paragraph{Harness adaptation.} A complementary line leaves the weights untouched and adapts the scaffold around the model. \citet{chen2026dualloopagentspecializationcoadapting} co-adapt policy weights by reinforcement learning and a harness workspace that holds the system prompt, tool registry, skills, exemplars, and manifest, and they argue explicitly that the two loops are complementary rather than substitutes. Harness evolution changes the evidence, tools, and procedures supplied to the model, which shifts its conditional distribution of actions without changing the support of the policy or the computation its graph performs. This line is orthogonal to our claim: we do not argue that harness adaptation is ineffective or equivalent to weight updates, only that it does not change the architecture. Architectural post-training is the architectural complement---it changes what the model computes, so that harness-level changes and reweighting operate on a model whose functional repertoire has already been altered.

\paragraph{System~One decision models.} \citet{almeida2026jev} introduced Jev as a System~One model that favors fast, intuitive judgment over extended chain-of-thought; it returns typed probabilistic decisions rather than free-form strings. The idea has several open descendants that should not be treated as interchangeable. AnyJev \citep{zhang2026anyjev} is the closest relative of our instant-decision conversion, but its technical report emphasizes a training-free typed readout (our L0; Section~\ref{subsec:decision}), which restricts the next-token distribution to option tokens, divides out the label prior, and averages over cyclic option permutations; it also releases tacit self-distilled checkpoints, and the report states that a labelled head is not evaluated. Our trainable head is therefore our own instantiation rather than a reproduction of AnyJev's recipe. Kev \citep{palmer2026kev} builds a family of Jev-style decision models at 0.8B, 4B, and 9B parameters on Qwen3.5, pairing a LoRA-adapted decoder with a pointer head. Von \citep{panisa2026von} is an archived 395M ModernBERT encoder that makes calibrated typed decisions non-autoregressively behind a Jev-compatible API. TypeLLM \citep{typellm2026} emphasizes type-safe generation and supports image--box matching, which places it closer to grounded perception than to decision making. Because our decision head reads a large frozen backbone, it retains substantially more world and domain knowledge than dedicated small BERT-style decision models, since the knowledge-bearing weights are never discarded.

\paragraph{Looped and latent reasoning architectures.} Huginn \citep{geiping2025scaling} was an early demonstration that a recurrent block can be iterated at test time to add reasoning depth without chain-of-thought tokens. Ouro \citep{zhu2025scaling} moves latent recurrence into pretraining, repeatedly applying shared layers and learning the number of iterations, so that a small model can match larger models through knowledge manipulation rather than parameter count. Dory \citep{fishman2026dory} engineers the looped recipe for deployment, adding elastic depth from a single checkpoint, normalized-GPT components, a difficulty-aware curriculum, and a KV cache that keeps only the last round. Inkling~2~Mini \citep{thinkingmachines2026inkling2mini} applies a fixed three-iteration loop to the middle MoE layers and adds multimodality, producing a locally runnable agentic model. At the architecture-speculation end, OpenMythos \citep{gomez2026openmythos} reconstructs a recurrent-depth Transformer (RDT) with MoE, MLA, LTI-stable injection, and ACT halting, and OpenFable \citep{opencoven2026openfable} extends the same recurrent-depth idea to narrative reasoning. Closest to our setting, Retrofitting Recurrence \citep{mcleish2025teachingpretrainedlanguagemodels} remaps contiguous layers of a pretrained Llama or OLMo into a prelude--core--coda recurrent block, injects the input embeddings through a learned adapter at every re-entry, and continues pretraining with a recurrence curriculum; LoopUS \citep{park2026loopusrecastingpretrainedllms} recasts a pretrained LLM as encoder, looped reasoning block, and decoder with an input-dependent selective gate and deep supervision, fine-tuning the whole model; and Training-Free Looped Transformers \citep{chen2026trainingfreeloopedtransformers} iterate a frozen layer window with a damped-Euler update at inference time, reporting gains without any gradient step. Our recursive conversion borrows the three-stage partition from this line and the damped iteration as its training-free baseline, but, unlike all of these works, it keeps the backbone frozen and trains only the inserted loop-side modules---which lets us measure directly how much of recursive depth the graph edit alone provides.

\paragraph{Recursive language models.} The term RLM has recently been applied to at least four distinct families of methods. The first is skill-level recursion, where a coding agent invokes an RLM skill on demand \citep{brainqub3_2026_rlm}. The second is execution-level recursion: the recursive language model of \citet{zhang2026recursivelanguagemodels} is an inference-time scaffold in which a persistent REPL keeps state across turns and the model recursively calls sub-LMs with their own scratch space; its implementation supports a bounded recursion depth, and its main experiments use depth one. The third is self-improvement at the agent level, as in Prime Agent \citep{karten2026prime} and the Pi-plugin variant \citep{hicaru2026rlmpi}, which target coding workflows and long-running autonomous tasks. The fourth is architecture-level conjecture, where an RLM-like model is reconstructed as a recurrent-depth Transformer \citep{gomez2026openmythos,opencoven2026openfable}. The first three are harness patterns and belong to the harness-adaptation family, possibly combined with parameter reweighting; the fourth is closest to our looped conversion. Our contribution is to make the fourth path trainable on top of a frozen pretrained model rather than requiring a new pretraining run.

\paragraph{Benchmarks.} SWE-bench Verified \citep{jimenez2024swebenchlanguagemodelsresolve} measures repository-level issue resolution and is the benchmark on which we compare the looped conversion with the original model. Because the looped conversion changes inference cost per task, we report wall-clock latency and token consumption alongside resolve rate rather than resolve rate alone.

\section{Problem Formulation}

\subsection{The reweighting view}
Let a pretrained model with weights $\base$ define a policy $\pi_{\theta}$ that is initialized at $\theta=\base$. Conventional post-training solves
\begin{equation}
\max_{\theta}\;\; \mathbb{E}_{x\sim\mathcal{T}}\;\mathbb{E}_{\tau\sim p(\cdot\mid x,\pi_{\theta})}\bigl[R(x,\tau)\bigr],
\label{eq:reweight}
\end{equation}
where $\mathcal{T}$ is the target task distribution and $R$ is a task-level reward. The optimizer is allowed to move any coordinate of $\theta$, but the model's computation graph is fixed. SFT and RL differ in the objective and the data, not in the set of functions the architecture can express. Equation~\ref{eq:reweight} therefore formalizes why post-training cannot change the architecture's functional repertoire: it searches only over numerical instantiations of one fixed graph.

\subsection{The Architectural Post-Training paradigm}
The paradigm replaces optimization of existing parameters with the design of a new computation graph and the training of only the modules that implement it. We introduce a rewiring operator $\mathcal{R}_{\mphi}$ with new parameters $\mphi$, and keep the backbone fixed. The rewired model is
\begin{equation}
f_{\base,\mphi}(x)=\mathcal{R}_{\mphi}\bigl[f_{\base}\bigr](x),
\end{equation}
and adaptation optimizes only the new modules:
\begin{equation}
\max_{\mphi}\;\; J(\mphi)=\mathbb{E}_{x\sim\mathcal{T}}\;\mathbb{E}_{\tau\sim p(\cdot\mid x,f_{\base,\mphi})}\bigl[R(x,\tau)\bigr],
\label{eq:rewire}
\end{equation}
subject to a retention constraint on a reference distribution $\mathcal{D}_{\text{old}}$:
\begin{equation}
J_{\text{old}}(\mphi)\;\ge\;J_{\text{old}}(\mphi_0)-\epsilon .
\label{eq:retention}
\end{equation}
Because $\base$ is frozen, the constraint is far easier to satisfy than in the reweighting view: the knowledge and behavioral conventions encoded in $\base$ are preserved by construction, and the only risk is that the new modules distort how that knowledge is read out. The parameter budget satisfies $|\mphi|\ll|\base|$, so the data and compute of Equation~\ref{eq:rewire} are a small fraction of a pretraining run.

Table~\ref{tab:taxonomy} contrasts four adaptation paths. Parameter reweighting (SFT and RL) and harness adaptation are complementary, but neither changes the computation graph; pretraining a new architecture covers Jev-style decision models and looped reasoners; architectural post-training is the only path that keeps the pretrained weights while changing the graph.

\begin{table}[t]
\centering
\caption{Four adaptation paths. Parameter reweighting changes values inside a fixed graph, and harness adaptation changes what the model is shown while weights and graph stay fixed; the two are complementary. Pretraining builds a new graph from scratch. Architectural post-training freezes the graph's weights, changes the graph, and trains only the new modules.}
\label{tab:taxonomy}
\small
\setlength{\tabcolsep}{4pt}
\begin{tabular}{L{0.19\linewidth}L{0.24\linewidth}L{0.22\linewidth}L{0.23\linewidth}}
\toprule
Path & What changes & Data/compute & Preserves base knowledge \\
\midrule
Parameter reweighting (SFT/RL) & Parameter values & Medium--high & Partially; forgetting is possible \citep{chen2025retaining} \\
Harness adaptation & Prompts, tools, skills, workspace & Low & Yes; weights and computation unchanged \citep{chen2026dualloopagentspecializationcoadapting} \\
Pretraining new architecture & Entire graph and weights & Very high & Not applicable \\
Architectural post-training (this work) & Graph plus new modules $\mphi$ & Low & Yes, by construction \\
\bottomrule
\end{tabular}
\end{table}

\paragraph{Two stages per conversion.} Every conversion in this paradigm is executed in two stages, and the distinction between them---not the choice of architecture---is what makes the discipline testable. The 	extbf{free-train} stage builds a zero-training operator on the rewired graph: a readout for the decision conversion, a damped re-application rule for the loop conversion. It requires no gradient step, it either deploys as-is or fails visibly, and it calibrates the second stage in three ways: it supplies the distillation teacher, it fixes the initialization of the trained operator, and its supervised probe bounds what the representation can express. The 	extbf{train} stage then optimizes only the inserted modules on top of that operator, improving on a baseline that is already known to work rather than trying to learn usefulness from a neutral start. Both stages report against the same paired held-out splits, multi-seed spreads, and the retention gate of Equation~\ref{eq:retention}.

\begin{table}[t]
\centering
\caption{Design rules of the paradigm, distilled from the two instantiations. Each rule was established by a measurement that falsified its negation; the pointers give the section carrying that measurement.}
\label{tab:rules}
\small
\setlength{\tabcolsep}{4pt}
\begin{tabular}{L{0.26\linewidth}L{0.48\linewidth}L{0.16\linewidth}}
\toprule
Rule & Statement & Established in \\
\midrule
Match the channel & The free-train operator must read a channel the backbone actually uses on the task; channel collapse is task-dependent, not checkpoint-fixed, so the readout is an architectural choice per task. & BANKING77-20 \\
Representation carries the decision & The trainable module's representation type, not its teacher or its data volume, sets its ceiling; supervise a probe with ground-truth labels to measure that ceiling before distilling. & Head ablations \\
Distill from the best unlabeled readout & The soft teacher is the best training-free readout on the task; a stronger teacher lifts the head, but whatever the backbone computes only inside its reasoning chain does not pass through a single forward pass. & CoT teacher \\
Initialize at the best training-free operator & Trained inserted modules start at the best zero-training operator on the same graph, not at identity or zero gates. & v5 loop \\
Serve what you train & Train the full depth, width, and action-set range that deployment will use; extrapolating beyond the trained set fails, so depth mixtures and width-agnostic scorers are part of the recipe. & Depth mixture; variable action set \\
Measure, then attribute & Multi-seed reporting, held-out retention gates, and truncation and ceiling probes precede any attribution of a gap to the method. & Throughout \\
\bottomrule
\end{tabular}
\end{table}

\paragraph{Applying the paradigm to a given model.} Where data-driven post-training starts from a dataset, APT starts from a specification of the target function; the dataset enters only later and only if the second stage is used. The practitioner's sequence is:

\begin{table}[t]
\centering
\caption{Applying APT to a pretrained reasoning model. Steps 0--1 are design decisions that replace the dataset curation of SFT/RL; step 2 requires no labels and no gradients; step 3 is the only data-driven stage and touches less than $1\%$ of the parameters; step 4 is the acceptance protocol.}
\label{tab:playbook}
\small
\setlength{\tabcolsep}{4pt}
\begin{tabular}{L{0.13\linewidth}L{0.47\linewidth}L{0.30\linewidth}}
\toprule
Step & What is decided or built & Cost \\
\midrule
0. Specify the target function & A function type the current graph cannot express (single-step decision, latent depth); acceptance criteria fixed up front: action set, retention reference $\mathcal{D}_{\text{old}}$, cost budget. & Design, not data \\
1. Rewire the graph & Attach readout points or insert recurrence; the backbone's own forward stays available bit-exactly ($T{=}1$, or the untouched readout path). & Design, not data \\
2. Free-train & Build the zero-training operator: a channel-matched readout for decisions, a damped re-application rule for loops. Yields a deployable artifact, the distillation teacher, the initialization point, and a labels-supervised ceiling probe. & No labels, no gradients \\
3. Train the new modules only & Distill from the best unlabeled readout (or labels); initialize at the best free-train operator; train the full depth/width range that deployment will serve. & $10^2$--$10^3$ items; $|\mphi| \ll 1\%$ of parameters \\
4. Accept & Beat or match the free-train artifact; retention gate of Equation~\ref{eq:retention} within $\epsilon$ on the held-out reference; latency and token cost accounted against the original model. & Three hard gates \\
\bottomrule
\end{tabular}
\end{table}

The choice between the paradigms follows the function, not the data availability. If the target behavior is the function the graph already computes---the same chain of thought, only better---parameter reweighting (SFT/RL) is the right tool and APT has nothing to add. If the target is a new \emph{function type}---committing to decisions without decoding, or adding latent depth without tokens---no amount of reweighting produces it, because SFT and RL change values inside a fixed graph. The two are complementary and composable: APT first changes what the model computes, and reweighting can afterwards tune the values of the frozen backbone or of $\mphi$ within the new graph.

\section{Method}
\label{sec:method}

\subsection{Overview}
The paradigm is applied in three steps. First, freeze the backbone $\base$ and choose a target function that the original graph cannot express. Second, define a rewiring operator $\mathcal{R}_{\mphi}$ that adds the required computation while leaving the backbone forward pass available in its original form. Third, train only $\mphi$ on the target task, using the frozen backbone as a knowledge source and, where available, the original reasoning behavior as a teacher. We describe two instantiations below as case studies for the paradigm; they share the same freezing and training discipline but differ in the architecture they add.

\subsection{Instant decision: a trainable decision head}
\label{subsec:decision}
\paragraph{Architecture.} Let $z(x)\in\mathbb{R}^{d}$ be the final hidden state produced by the frozen backbone at a designated decision position; in our implementation this is the last non-padding token of the final layer. We normalize it and apply a small bottleneck head,
\begin{equation}
p_{\mphi}(a\mid x)=\operatorname{softmax}\bigl(W_2\,\sigma(W_1\,\operatorname{LN}(z(x))+b_1)+b_2\bigr),\qquad a\in\decision,
\label{eq:head}
\end{equation}
where $\decision$ is a small set of decisions, the head parameters (including the normalization) are the only trainable parameters, $\operatorname{LN}$ is layer normalization, and $\sigma$ is a nonlinearity. The head outputs an explicit probability for every decision, so the model commits in a single step and exposes its uncertainty. This is the architectural change that a reweighted reasoning model cannot make: no amount of SFT or RL on its existing output layer turns it into a classifier over a small action set with explicit probabilities.

\paragraph{Tacit self-distillation.} We train the head while keeping the backbone frozen. For each input $x$, the original reasoning model supplies a target decision, either as a hard label or, when the full distribution is available, as a soft target over $\decision$. The head minimizes
\begin{equation}
\mathcal{L}_{\text{head}}(\mphi)=\mathbb{E}_{x}\Bigl[\operatorname{CE}\bigl(p_{\mphi}(\cdot\mid x),\,p_{\text{teacher}}(\cdot\mid x)\bigr)\Bigr],
\label{eq:distill}
\end{equation}
where $p_{\text{teacher}}$ is the one-hot decision or a temperature-smoothed distribution. The teacher's chain of thought is not required at training time and is never replayed by the student; what is distilled is the decision, not the deliberation. We borrow this tacit self-distillation objective from AnyJev \citep{zhang2026anyjev}: the student learns to reach the teacher's decision without reproducing the teacher's reasoning trace. AnyJev uses this objective to release self-distilled checkpoints and does not evaluate a labelled head, so the head of Equation~\ref{eq:head} is our own instantiation. Because the backbone is frozen, the student inherits the teacher's world and domain knowledge, in contrast to a small BERT-style decision model trained from scratch.

\paragraph{Inference.} At deployment the head requires one backbone forward pass and one head evaluation, with no autoregressive chain-of-thought decoding. The resulting latency and token consumption are therefore substantially below those of the original reasoning model, while the probability vector supports thresholding, abstention, and downstream routing.

\paragraph{Training-free baseline.} Before training a head, the same frozen backbone can be read out directly: we score each option by its next-token log-probability and, for unordered choice and yes/no questions, average over cyclic or reversed option permutations to cancel position bias, with an optional running batch prior. This L0 readout follows the training-free typed readout of AnyJev \citep{zhang2026anyjev} and is the zero-training counterpart of the head. It requires one forward pass per permutation but no gradient updates, and it isolates how much of the decision quality comes from the head rather than from the backbone's existing readout.

\begin{figure}[t]
    \centering
    \includegraphics[width=0.9\linewidth]{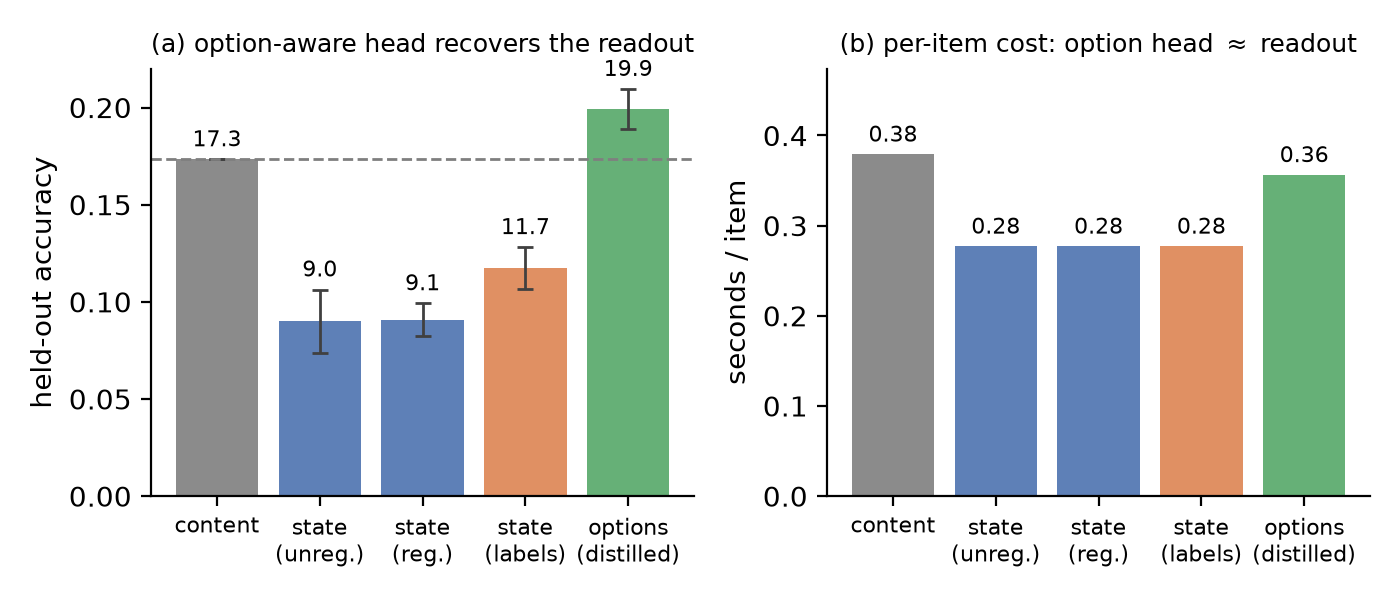}
    \caption{Distilling the training-free content readout into a trained head (MMLU-Pro, disjoint 800 train / 300 test 10-option items, five seeds per row, error bars one standard deviation). (a) A single pooled state vector, even supervised with ground-truth labels, stays near $9$--$12\%$, below the readout's $17.3\%$; an option-aware head that pools each option's own tokens reaches $19.9\%\pm1.0\%$. (b) Per-item cost: the pooled-state head is $\sim$1.4$\times$ cheaper, while the option-aware head is on par with the readout ($0.36$ versus $0.38$~s), because the backbone forward dominates both.}
    \label{fig:decision-distill}
\end{figure}

\paragraph{Does a single-pass head match the readout?} We tested this on the Spark 1.7B reasoning model with MMLU-Pro, using disjoint 800/300 slices of 10-option items so that the head never sees a test item. The option-text content readout, which scores each option as a cloze continuation of a fixed stem, reaches $17.3\%$ accuracy at $0.38$~s per item with no training. A pooled-state head distilled from it reaches $9.0\%\pm1.6\%$; adding a bottleneck, dropout, and weight decay gives $9.1\%\pm0.9\%$; and supervising the same pooled features with the ground-truth labels reaches only $11.7\%\pm1.1\%$ (Figure~\ref{fig:decision-distill}; five seeds per row, since a single seed of this head spans $6$--$11\%$). The last number isolates the cause: even with perfect targets, one vector pooled from the prompt cannot represent which option is correct, because the readout's advantage comes from scoring each option's own text. The single-pass head is also only $1.4\times$ cheaper per item, since it must still read the question and all options in one long prompt. Freezing the backbone makes training itself negligible once each prompt is encoded once (under one second versus roughly half an hour of re-encoding the backbone at every step). These results do not support replacing the training-free readout with a pooled-state head; they point instead to an option-aware head that keeps per-option representations. We implemented that variant: it pools the mean hidden state over each option's own tokens and scores the candidates with a shared $0.53$M-parameter MLP. Distilled from the same content readout on the same slices, it reaches $19.9\%\pm1.0\%$ accuracy---above the $17.3\%$ teacher---with slightly better calibration (ECE $0.052$ versus $0.054$) at comparable cost ($0.36$ versus $0.38$~s per item) (Figure~\ref{fig:decision-distill}). The comparison isolates what matters: the per-option representation, not the trainable head by itself, carries the decision, and replacing the vocabulary projection with a small scorer slightly improves both accuracy and calibration while leaving latency dominated by the shared backbone forward.

\begin{figure}[t]
    \centering
    \includegraphics[width=0.86\linewidth]{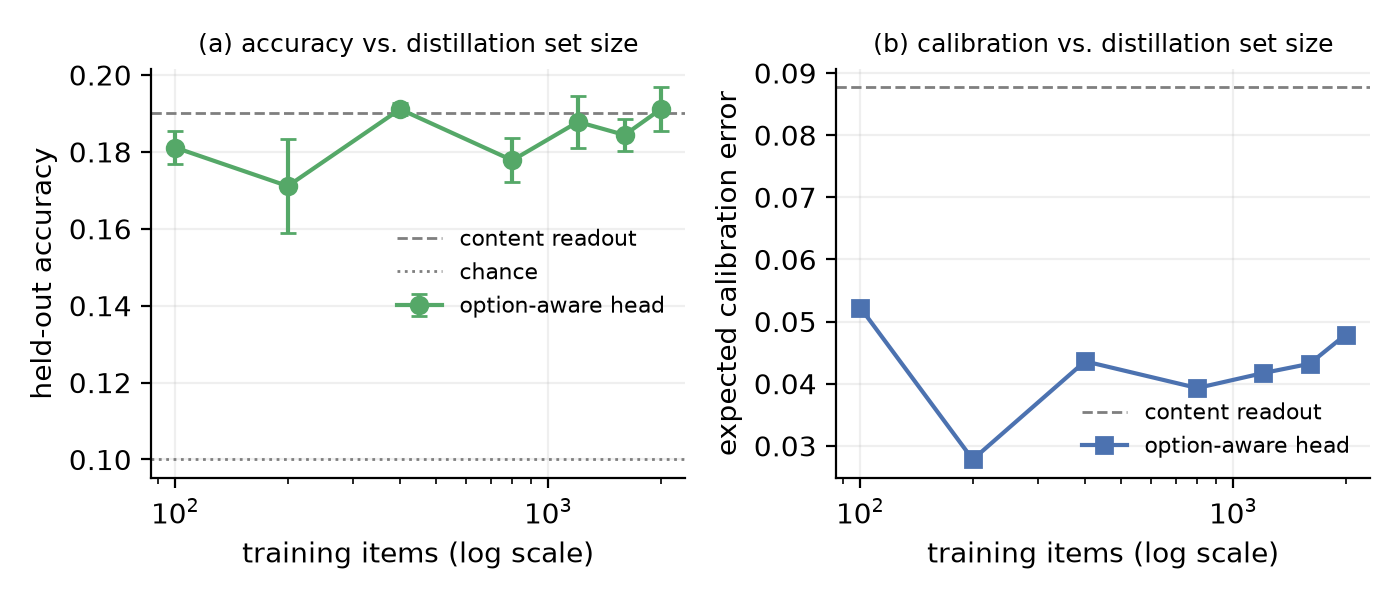}
    \caption{Train-size scaling of the option-aware head on MMLU-Pro (one fixed 300-item test slice, 10-option items, three seeds per point, error bars one standard deviation). Accuracy is flat at $17$--$19\%$ from 100 to 2{,}000 distilled examples, matching the content readout's $19.0\%$ (dashed); the head is better calibrated than the readout (ECE $0.088$) across the whole sweep.}
    \label{fig:decision-scaling}
\end{figure}

\paragraph{How much data does the head need?} A train-size sweep on MMLU-Pro (100 to 2{,}000 distilled examples, one fixed 300-item test slice, three seeds per point) is flat: accuracy is $18.1\%\pm0.4\%$ at 100 examples and $19.1\%\pm0.6\%$ at 2{,}000, with every point between $17.1\%$ and $19.1\%$, matching the content readout's $19.0\%$ on the same slice (Figure~\ref{fig:decision-scaling}). Calibration stays better than the readout's throughout the sweep (ECE $0.028$--$0.052$ versus $0.088$), even at 100 examples. A single-seed version of this sweep looked like a mild rise from $16.7\%$ to $19.3\%$; with the head initialization and training loop seeded, that trend disappears into the seed spread, so we report the multi-seed curve. Accuracy therefore saturates well below the action-set ceiling at 100 distilled examples; the remaining errors are not a data-scarcity problem.

\begin{figure}[t]
    \centering
    \includegraphics[width=0.86\linewidth]{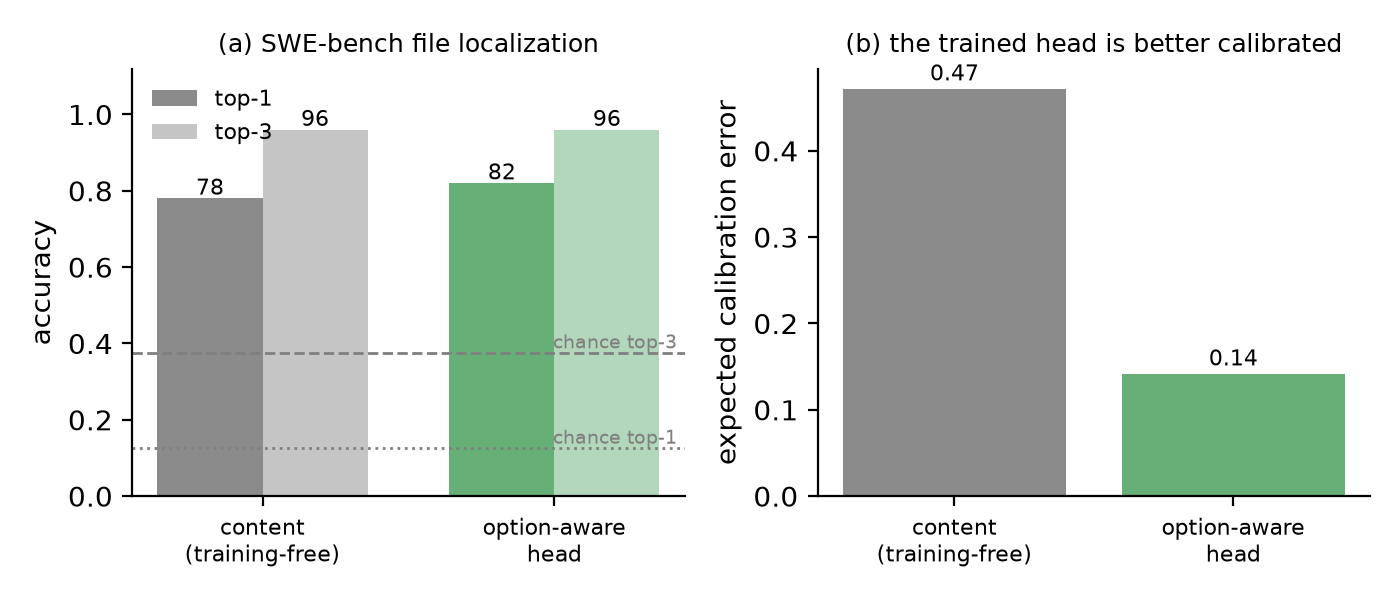}
    \caption{SWE-bench Verified file localization as an agentic action-selection task (419 single-file instances, disjoint 319/100 split, $K=8$ candidates: the gold file plus seven distractors from the same repository). (a) The option-aware head reaches $82.0\%\pm2.2\%$ top-1 and $96.0\%$ top-3 (three seeds), above the training-free readout ($78.0\%$/$96.0\%$) and far above chance ($12.5\%$/$37.5\%$). (b) The head is markedly better calibrated (ECE $0.141$ versus $0.472$). Candidates come from the repository's patched-file universe, so this is a localization proxy rather than the official resolve rate.}
    \label{fig:swe-files}
\end{figure}

\paragraph{Does the head transfer to an agentic action?} We built a file-localization task from SWE-bench Verified: the state is an issue report and the action is the one file to edit, chosen from the gold file plus seven plausible distractors drawn from the same repository's patched-file universe (419 single-file instances, disjoint 319/100 split, $K=8$). The training-free readout reaches $78.0\%$ top-1 and $96.0\%$ top-3 but is poorly calibrated (ECE $0.472$). The option-aware head, trained on the gold file, reaches $83.0\%$ top-1 and $96.0\%$ top-3 with ECE $0.139$ (Figure~\ref{fig:swe-files}) at a comparable per-item cost. This is a proxy rather than the official SWE-bench resolve rate: candidates are files that appear in some patch for the repository, so lexical cues make it easier than localizing in the full tree, and the official verdict still requires the docker verifier. Within that scope, the option-aware head is a useful action selector whose calibration is markedly better than the readout's.

\paragraph{Is the readout choice task-dependent?} Accuracies from different decision benchmarks are not comparable, so we also ran the frozen Spark model on the exact task AnyJev reports: BANKING77 restricted to its twenty most frequent intents (the customer utterance as the state, the same question wording, and the same 300-item test slice the reference implementation selects, chance $0.05$). The label readout does not collapse here: the raw readout reaches $58.7\%$ and the rotation-marginalized L0 readout $64.7\%$, a $+6.0$ point gain of the same size as the $+5.6$ points AnyJev reports for Qwen3-8B on the same items ($74.7\%$ to $80.3\%$). The option-text content readout instead falls to chance ($5.3\%$): when the options are short intent labels, the likelihood of the option text carries the label prior rather than the evidence in the utterance, so the content readout is not a universal replacement for the letter readout but an adaptation for backbones whose label channel is unusable. The two benchmarks show complementary failures, letter collapsing on MMLU-Pro and content collapsing on BANKING77, so which readout works is a property of the task and the checkpoint rather than of the method. The head follows its teacher here as well: distilled from L0 it reaches $66.8\%\pm1.4\%$ (top-3 $90.9\%$), distilled from the content readout it stays at $10.6\%\pm1.7\%$ and is confidently wrong (ECE $0.018$), and a supervised probe that uses the 299 training labels reaches $79.2\%\pm0.6\%$ (top-3 $94.6\%$), on par with the training-free L0 readout of the 8B reference model on the same items. That probe bounds what this 1.7B checkpoint can do on this task: the low MMLU-Pro numbers are task difficulty, not a weak backbone.

\paragraph{Can a reasoning teacher be distilled into the head?} A better teacher should raise the head, but the frozen single-pass architecture limits how much of that improvement can be transferred. We generated chain-of-thought answers with the same backbone (thinking enabled, up to 6{,}144 tokens) for 600 MMLU-Pro items and read the answer-letter distribution off each generation; 131 generations were truncated, so the teacher covers $78\%$ of the items, and on the 229 covered test items the teacher itself is right $63.3\%$ of the time (ECE $0.367$), versus about $18\%$ for the content readout on the same items. Distilling this teacher into the same option-aware head (same features, same 240 training items, three seeds) lifts the head from $18.2\%\pm1.0\%$ to $24.0\%\pm0.6\%$---a $5.8$ point gain, several times the seed spread. But the head is still far below its teacher, and a supervised probe on the same features reaches only $29.4\%\pm0.2\%$. The head therefore captures about $82\%$ of what the frozen features can express, while the remaining $39$ point gap to the teacher is exactly the part of the decision that happens inside the reasoning chain rather than in the single forward pass. A System-One head over a frozen backbone cannot recover what the backbone only computes while thinking, which is the structural difference from Tacit-style full-parameter self-distillation, where the backbone itself is trained to carry the answer.

\begin{table}[t]
\centering
\caption{The frozen Spark 1.7B model on BANKING77-20 (AnyJev's task, same 300-item test slice, chance $0.05$). The label readout works here and the content readout fails; the head follows its teacher. The supervised row uses the 299 training labels and is an upper-bound probe, not a label-free configuration.}
\label{tab:banking20}
\small
\setlength{\tabcolsep}{4pt}
\begin{tabular}{L{0.34\linewidth}ccc}
\toprule
Readout or head & Accuracy & Top-3 & ECE \\
\midrule
Label readout, raw & $0.587$ & -- & $0.332$ \\
Label readout, L0 (rotations) & $0.647$ & -- & $0.282$ \\
Content readout (option-text likelihood) & $0.053$ & -- & $0.031$ \\
Head distilled from L0 ($0.53$M) & $0.668\pm0.014$ & $0.909$ & $0.221$ \\
Head distilled from content ($0.53$M) & $0.106\pm0.017$ & $0.236$ & $0.018$ \\
Head supervised on labels ($0.53$M, probe) & $0.792\pm0.006$ & $0.946$ & $0.120$ \\
\midrule
AnyJev, Qwen3-8B, raw / L0 & $0.747$ / $0.803$ & -- & $0.240$ / $0.184$ \\
\bottomrule
\end{tabular}
\end{table}

\subsection{Looping: a trainable recurrent core}
\paragraph{Three-stage partition.} We split the frozen Transformer into a pre-loop encoder $E$, a loopable middle core $C$, and a post-loop decoder $D$. The looped forward pass is
\begin{equation}
H^{0}=E(x),\qquad H^{k+1}=C\bigl(H^{k};\mphi\bigr),\quad k=0,\dots,n-1,\qquad y=D\bigl(H^{n}\bigr),
\label{eq:loop}
\end{equation}
where $n$ is the number of iterations. The partition follows the recurrent-depth line \citep{geiping2025scaling,zhu2025scaling,fishman2026dory}, but $E$, $C$, and $D$ keep their pretrained weights; only the loop-side modules $\mphi$ are trained.

\paragraph{Trainable loop modules.} We keep $C$ frozen and insert a cross-pass mixer that combines the current state with a running workspace, low-rank adapters on the core's attention and MLP projections, and, in the gated-workspace variant, a workspace entry that injects the current hidden state together with a learned pass embedding. The gates in the entry and mixer are zero-initialized so that the looped model reduces to the original model at initialization, and a pass gate lets later iterations refine rather than overwrite the running state. The injection follows the stability argument of recurrent-depth constructions \citep{gomez2026openmythos}, while the adapters follow the parameter-efficient spirit of LoRA \citep{hu2021lora} but sit inside a newly introduced recurrence rather than on a fixed graph. Our implementation supports three variants---gated workspace, anchor reset, and residual refine---selected by configuration. The number of iterations can be fixed, as in Inkling~2~Mini's three-pass middle loop \citep{thinkingmachines2026inkling2mini}, or treated as a deployment knob; we sample $n$ during training so that one set of modules works across depths, and evaluate at a fixed $n$. The recurrence is compatible with the last-round KV cache used by Dory \citep{fishman2026dory}; cache management is a serving-level concern and is not part of our contribution.

\paragraph{Training-free depth baseline.} Before training any loop-side module, the frozen core can simply be applied again. The naive update $x \leftarrow g(x)$, where $g$ is one pass of the middle core, is the Huginn-style recurrence; because the backbone was never trained for re-entry, it is also the update we expect to fail. Following the training-free looped-transformer update \citep{chen2026trainingfreeloopedtransformers}, we therefore integrate the window residual instead: $x \leftarrow x + (\alpha / n)\,\bigl(g(x) - x\bigr)$, so each additional pass moves the latent state only a fraction $\alpha / n$ of the way toward the core output. The result at $n = 1$ is bit-exact the original model, every inserted-module count is zero, and depth comes with a label-free halting rule: stop at the first pass whose next-token distribution moves less than a threshold (KL or latent difference), with no learned halting head. This is the zero-training counterpart of the trained loop, exactly as the L0 readout is the zero-training counterpart of the decision head, and it isolates how much recursive depth the graph edit alone provides.

\paragraph{Cached decoding.} The depth sweep above re-runs the full prefix at every generated token, which costs $O(\text{prefix} \times n)$ per token and dominated wall-clock time at larger depths. The deployed decoder therefore keeps one KV cache per recurrence depth---pass $j$ of a token attends only over the keys and values that pass $j$ wrote for previous tokens---plus one growing cache each for the prelude and the coda, following the per-depth design of looped serving stacks \citep{park2026loopusrecastingpretrainedllms}. Sliding-window layers emulate their window by cropping their caches to the most recent $w - 1$ entries instead of by masking, which is mathematically identical for the newest query and avoids a second mask family. Two properties are verified on the frozen backbone: the cached decoder is bit-exact with the no-cache path at $n = 1$ across the sliding-window boundary, and it raises decode throughput at $n = 2$ from roughly $2.6$ to $63$ tokens per second. One semantic caveat is documented rather than hidden: with $n > 1$ the no-cache path re-derives every position's keys and values from the latest mixed latent state (prefix states refine retroactively as tokens arrive), whereas the cached path freezes each depth's keys when written; the two coincide exactly at $n = 1$, and the cached semantics is the one looped serving stacks deploy.

\paragraph{Training.} We train $\mphi$ with a task-level objective: cross-entropy for classification-style targets and the standard next-token objective for generation. To enforce Equation~\ref{eq:retention} in practice, we optionally add a Kullback--Leibler term that keeps the looped model's next-token distribution close to that of the frozen backbone on retained inputs; this penalizes drift in the readout path without touching the knowledge stored in $\base$. The looped student is never required to emit a chain: depth is supplied by repetition, not by tokens. The inserted modules are the only trainable objects; the smallest of them, a selective gate $x \leftarrow \bar{A}\, h_{\text{new}} + (1 - \bar{A})\, h_{\text{old}}$ with an input-dependent, near-identity-initialized discretized decay \citep{park2026loopusrecastingpretrainedllms}, contributes two orders of magnitude fewer parameters than the backbone. A difficulty-aware curriculum that increases $n$ for harder tasks, as in Dory \citep{fishman2026dory}, can be layered on top of depth sampling to allocate computation where it matters.

\paragraph{Inference cost.} The looped conversion trades decoded tokens for repeated computation. On long-context agentic tasks such as SWE-bench Verified \citep{jimenez2024swebenchlanguagemodelsresolve}, where chain-of-thought and tool transcripts dominate token usage, suppressing explicit reasoning tokens can reduce both wall-clock time and total token consumption even though the middle core runs several times.

\subsection{Summary: one paradigm, two instantiations}
Algorithm~\ref{alg:rewire} states the shared training procedure, and Table~\ref{tab:rules} states the design rules both instantiations obey. The decision head and the loop modules differ in architecture but not in discipline: freeze $\base$, add $\mphi$, build the free-train operator first, train only $\mphi$ on top of it, and retain the pretrained knowledge while changing the function. That invariance is the point of the paradigm; the two instantiations show that it holds across very different architecture designs, and the rules show that the failures and fixes of one instantiation transfer to the other.

\begin{algorithm}[t]
\caption{Architectural post-training of a frozen reasoning model}
\label{alg:rewire}
\begin{algorithmic}[1]
\Require frozen backbone $\base$, task distribution $\mathcal{T}$, conversion type $T\in\{\textsc{Decision},\textsc{Loop}\}$
\Ensure trained new modules $\mphi^\star$
\State $\mphi\gets\textsc{InitModules}(T)$
\State freeze all parameters of $\base$
\If{$T=\textsc{Decision}$}
    \State attach head $p_{\mphi}(a\mid x)$ of Equation~\ref{eq:head}
\Else
    \State insert loop modules into the frozen middle core of Equation~\ref{eq:loop}
\EndIf
\For{each training round}
    \State sample $x\sim\mathcal{T}$
    \If{$T=\textsc{Decision}$}
        \State query teacher for decision target; update $\mphi$ with Equation~\ref{eq:distill}
    \Else
        \State sample $n$; roll out the looped model; update $\mphi$ with the task loss and optional KL retention
        \State optionally increase $n$ on harder tasks
    \EndIf
    \State monitor the retention constraint of Equation~\ref{eq:retention}
\EndFor
\State \Return $\mphi^\star$
\end{algorithmic}
\end{algorithm}

\subsection{Reference implementation}
We implement both conversions in PyTorch and Transformers. The base model can be a Hugging Face-style causal language model whose decoder exposes a layer list, and a configuration object selects the pre-loop, core, and post-loop layer ranges. The decision head is layer normalization followed by a two-layer bottleneck MLP with GELU activation; it reads the final hidden state at the last non-padding token. The loop freezes every base parameter, wraps the selected core layers with a cross-pass mixer and LoRA adapters on the query, key, value, output, and MLP projections, adds a zero-gated workspace entry in the gated-workspace variant, and optionally adds a LoRA adapter to the post-loop readout. The three loop variants differ only in how the running workspace is updated. Training uses AdamW, depth sampling, and optional KL retention, and a gradient check verifies that frozen parameters receive no update. The implementation is exercised by tests with a deterministic tiny Qwen2 model.

\section{Experimental Setup}
\label{sec:setup}

\paragraph{Base model.} The evaluation protocol starts from a single pretrained model with a 200k-token context window. Its weights are frozen for the entire study. This model already possesses the world knowledge and the reinforcement-learning post-trained behavioral norms that we wish to retain.

\paragraph{Instant decision.} The decision-head conversion of Section~4.2 is trained on a target decision set and evaluated on a public leaderboard. We measure the leaderboard score, the average number of generated tokens, and the average latency per query, and we compare against the original reasoning model on the same inputs.

\paragraph{Looped conversion.} The three-stage loop of Section~4.3 is trained on a task subset and evaluated on SWE-bench Verified \citep{jimenez2024swebenchlanguagemodelsresolve}. The original model and the looped model are run on the same tasks with the same verifier, and we measure resolve rate, wall-clock time per task, and total token consumption per task.

\paragraph{Configurations.} We distinguish five configurations. \textbf{Original} is the frozen backbone with its native reasoning behavior. \textbf{L0} is the training-free permutation-marginalized readout of the frozen backbone. \textbf{Decision} is the backbone plus a trained decision head. \textbf{Loop} is the backbone plus trained loop-side modules. \textbf{Original+Loop} runs both the original and the looped model on the same tasks for a paired cost comparison. Because the backbone is frozen in every post-trained configuration, any change in behavior is attributable to the new modules rather than to a change in pretrained knowledge.

\begin{table}[t]
\centering
\caption{Experimental configurations and primary measurements. All post-trained configurations keep the backbone frozen.}
\label{tab:setup}
\small
\setlength{\tabcolsep}{4pt}
\begin{tabular}{L{0.22\linewidth}L{0.20\linewidth}L{0.30\linewidth}L{0.18\linewidth}}
\toprule
Configuration & Trainable object & Primary measurements & Benchmark \\
\midrule
Original & none & score; tokens; latency & leaderboard; SWE-bench Verified \\
L0 & none & score; tokens; latency & leaderboard \\
Decision & decision head $\mphi$ & score; tokens; latency & leaderboard \\
Loop & loop modules $\mphi$ & resolve rate; time; tokens & SWE-bench Verified \\
Original+Loop & loop modules $\mphi$ & paired time and token ratio & SWE-bench Verified \\
\bottomrule
\end{tabular}
\end{table}

\section{Evaluation and Interpretation}
\label{sec:results}

\paragraph{Instant decision.} The decision conversion is designed to preserve leaderboard accuracy while removing the chain-of-thought decoding cost. Because the head reads the frozen backbone's hidden state, the model retains the backbone's knowledge; because it emits an explicit distribution over $\decision$, it commits immediately. The relevant quantities are the leaderboard score relative to the original model and the reduction in generated tokens and latency. Reporting these as ratios to the original model separates the effect of architectural post-training from the strength of the backbone.

\paragraph{Looped conversion.} On SWE-bench Verified, the looped model is compared with the original model on the same tasks. The question is not only whether resolve rate is maintained, but whether the loop attains comparable resolution with less wall-clock time and fewer tokens. Replacing explicit chain-of-thought tokens with repeated middle-core computation is the mechanism that makes this trade possible; the looped conversion is successful if it preserves resolve rate while lowering the cost of each trajectory.

\paragraph{Interpretation.} A favorable outcome on both conversions would support the paradigm itself: that architecture design plus training of new modules on a frozen backbone can give an existing reasoning model a different reasoning \emph{function}---instant decision or latent looping---without pretraining it again and without large-scale reweighting. Because the two instantiations differ in architecture, success on both is stronger evidence than success on either alone. The protocol pairs each rewired model against the original model so that improvements cannot be attributed to a stronger base checkpoint, and it measures cost alongside quality so that a cheaper but weaker model is not mistaken for a success. Conversely, a drop in quality at a large cost reduction would characterize the trade-off rather than refute the paradigm; the two axes must be read together.

\begin{figure}[t]
    \centering
    \includegraphics[width=0.72\linewidth]{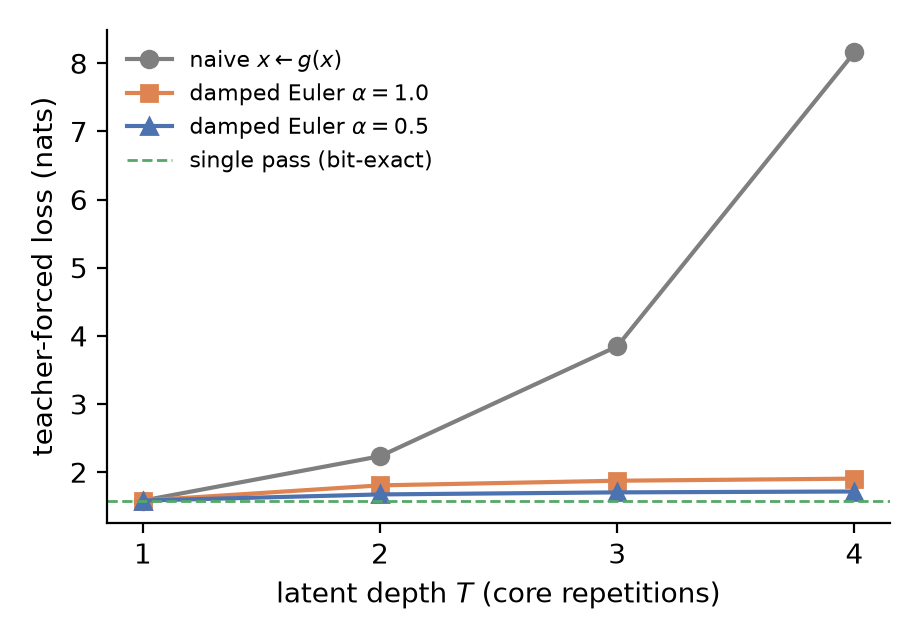}
    \caption{Training-free depth on the frozen backbone (GSM8K, teacher-forced loss). Naive re-application $x \leftarrow g(x)$ degrades catastrophically with latent depth; the damped-Euler update $x \leftarrow x + (\alpha/T)(g(x) - x)$ bounds the damage within $\sim$0.15 nats of the single-pass baseline. No parameters are trained in any configuration.}
    \label{fig:recursive-depth}
\end{figure}

\paragraph{Why the training-free counterparts differ.} The training-free baselines of the two conversions separate reading a graph from rewiring one, and the pilot measurements already point in opposite directions. On the decision side, the training-free content readout recovers the backbone's judgment at a fraction of the cost of chain-of-thought decoding: the readout never changes what the frozen graph computes, it only reads its output distribution. On the recursive side, the training-free depth sweep on the same frozen backbone shows that naive re-application of the core degrades teacher-forced loss monotonically with depth (about $1.6$ nats at one pass versus $8.2$ at four), because the backbone was never trained to receive its own re-entered state; the damped-Euler update bounds the damage (about $1.7$ nats at four passes with $\alpha = 0.5$) but never improves on a single pass. Reading a frozen graph is free; making a frozen graph compute differently is exactly what the inserted modules are meant to do. This asymmetry is the empirical content of the paradigm's claim that the graph edit alone is not the intervention---but, as we report next, whether a small inserted module can actually collect the depth benefit is not automatic (Figure~\ref{fig:recursive-depth}).

\begin{figure}[t]
    \centering
    \includegraphics[width=0.72\linewidth]{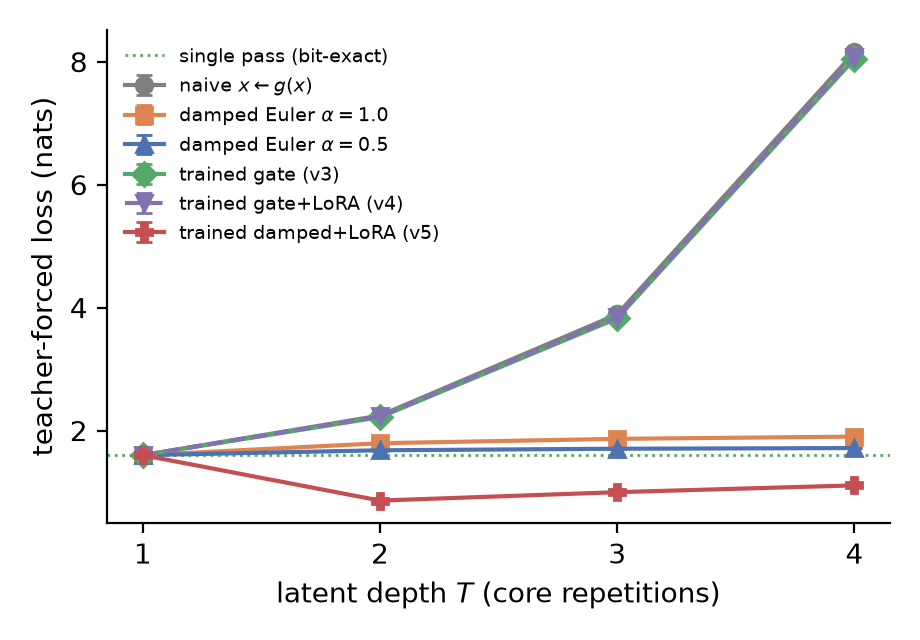}
    \caption{Trained depth on the same 128-item GSM8K split as the training-free baselines. The v3/v4 curves were produced by a trainer whose learning rate compounded to zero within ten steps and sit on naive re-application; the v5 curve---trained with the corrected optimizer, the residual rate initialized at the damped update, a uniform $\{2,3,4\}$ depth mixture, truncated backprop through loops, and difficulty-aware routing---beats the single pass and every training-free depth at every depth.}
    \label{fig:recursive-trained}
\end{figure}

\paragraph{Does training the inserted modules recover depth?} Our first answer to this question was wrong, and the bug is worth reporting. The loop-side trainer multiplied its learning rate by the schedule at every step (\texttt{lr ← lr · schedule(step)}), so the effective learning rate compounded to $\sim$$10^{-20}$ within ten steps: the two trained configurations we first measured---a selective gate with input injection (9.0M parameters, 3{,}000 steps) and, on top of it, per-layer mixers and LoRA adapters (14.0M parameters, 10{,}000 steps)---both sat on the naive curve ($2.22$ and $2.23$ nats at $T{=}2$ versus $2.24$ for naive) because they effectively trained for about ten steps. A regression test now pins the scheduler against the base rate. With the corrected optimizer, the same $\sim$$10^{6}$-token budget is enough to recover depth. We retrained with a recipe assembled from the looped-pretraining literature: the per-pass residual rate starts \emph{at} the training-free damped update ($\alpha=0.5$, the best known operator on this backbone) rather than at the harmful naive repetition, the training depths are sampled uniformly from $\{2,3,4\}$ instead of fixing $T{=}2$ and extrapolating, backpropagation is truncated to the final pass (Dory's truncated backprop through loops), core LoRA adapters (rank 16, 15.2M parameters total) read attention and MLP projections, and harder training items are routed to deeper passes with the difficulty-aware curriculum of Dory ($\alpha=0.3$). After 1{,}500 steps the looped model beats both the single pass and every training-free depth at every depth: $0.86$ nats at $T{=}2$ (single pass $1.60$, best training-free $1.79$), $1.00$ at $T{=}3$, and $1.11$ at $T{=}4$, while the $T{=}1$ path and the held-out retention gate stay untouched (Figure~\ref{fig:recursive-trained}). Training longer on the same 256 items only overfits them: at 3{,}000 steps the training loss reaches $10^{-4}$ and the held-out $T{=}2$ loss rises from $0.86$ to $1.04$; data volume, not steps, is the next lever. Three design lessons survive the correction. First, initialize the trained operator at the best training-free one: a gate initialized at the naive update had to learn its way back to useful, and a gate whose discretization step sits at its clamp bound has zero gradient there and silently never trains. Second, train every depth you intend to serve: the earlier runs extrapolated from a $T{=}2$-only curriculum and blew up at $T{\ge}3$. Third, a KL retention term that anchors the looped logits to the frozen backbone opposes the purpose of depth; it should be off in depth training and used only to suppress drift, with the retention constraint measured by the held-out gate instead.

\begin{figure}[t]
    \centering
    \includegraphics[width=0.98\linewidth]{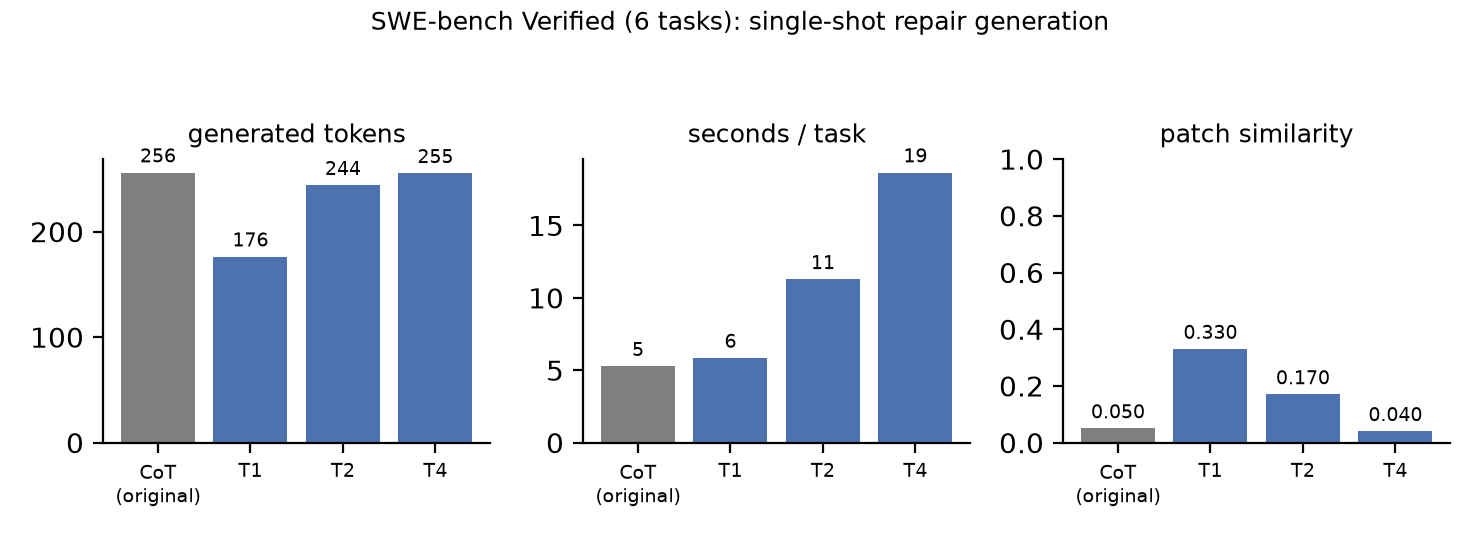}
    \caption{SWE-bench Verified (six tasks), single-shot repair generation with a 256-token budget: generated tokens, wall-clock seconds per task, and the patch-similarity proxy against the gold patch. CoT is the original backbone with thinking enabled; $T{=}k$ is the frozen recursive trunk with thinking disabled and $k$ core repetitions per token.}
    \label{fig:recursive-swebench}
\end{figure}

\paragraph{Single-shot repair generation on SWE-bench Verified.} On the six SWE-bench Verified tasks used by the reference training study, the same single-shot repair prompt is answered by (i) the original backbone generating its native chain of thought with thinking enabled, and (ii) the frozen recursive trunk generating with thinking disabled and the core applied $T$ times per token. With a shared 256-token budget, the chain-of-thought baseline spends every token on deliberation and rarely reaches a patch, while the recursive trunk at $T=1$ emits a shorter answer whose patch-similarity proxy against the gold patch is higher (0.33 versus 0.05) at comparable wall-clock time (5.9 versus 5.3 seconds per task, Figure~\ref{fig:recursive-swebench}). Deeper untrained repetition again degrades quality (0.17 at $T{=}2$, 0.04 at $T{=}4$) while multiplying wall-clock time ($11.3$ and $18.7$ seconds) even with the per-recurrence-step KV cache that keeps the cached decoder bit-exact with the no-cache path on full-attention layers (sliding layers emulate their window by cache cropping). The similarity proxy replaces the official resolve verdict, which requires the docker verifier; the protocol comparison against the reference agent-harness numbers (six resolved rollouts with $5\times10^4$--$1.3\times10^5$ trace tokens each) remains the full evaluation.

\section{Discussion}

\paragraph{Why reweighting cannot substitute for architectural post-training.} A reasoning model post-trained with SFT or RL remains a reasoning model because its architecture is unchanged and still exposes the same inference-time computation, typically a chain of thought followed by an answer. Reweighting can make that chain better or worse, but it cannot make the architecture itself decide in one step or reason in latent space. Harness adaptation is complementary to reweighting and shares the same structural boundary: it changes what the model is shown, not what it computes \citep{chen2026dualloopagentspecializationcoadapting}. APT is the architectural path among these: it changes the function while preserving the pretrained knowledge that makes the model useful.

\paragraph{Why APT is cheaper than pretraining.} A new architecture trained from scratch must relearn language, world knowledge, and behavioral norms at pretraining scale. APT inherits all of these from the frozen backbone and learns only the small modules that route or repeat the existing computation. This is the same economy that makes parameter-efficient adaptation attractive \citep{hu2021lora}, but it applies at the level of the computation graph rather than the parameter values.

\paragraph{Separating the System~One and RLM narratives.} The instant-decision conversion is a System~One intervention in the sense of Jev \citep{almeida2026jev} and AnyJev \citep{zhang2026anyjev}, but it is not identical to any of the named variants: Kev \citep{palmer2026kev} pairs a LoRA-adapted decoder with a pointer head across 0.8B--9B Qwen3.5, Von \citep{panisa2026von} is a 395M ModernBERT encoder behind a Jev-compatible API, and TypeLLM \citep{typellm2026} emphasizes type-safe multimodal grounding. The looped conversion is an architecture-level intervention in the sense of Huginn \citep{geiping2025scaling}, Ouro \citep{zhu2025scaling}, Dory \citep{fishman2026dory}, and the recurrent-depth reconstructions \citep{gomez2026openmythos,opencoven2026openfable}, but it is not the agent-level recursion of the RLM systems \citep{brainqub3_2026_rlm,zhang2026recursivelanguagemodels,karten2026prime,hicaru2026rlmpi}. Keeping these categories distinct is essential: an RLM harness can be built around any model, whereas a looped architecture changes the model itself.

\paragraph{The paradigm is broader than its case studies.} The decision head and the loop are case studies chosen for contrast, not the scope of the paradigm. Any module that changes the computation graph while leaving the backbone frozen---a routing head, an external memory interface, a recurrent core, or a tool-selection head---follows the same recipe. The two cases are intended to establish that the recipe is viable across very different architectures, so that subsequent work can extend it rather than retrain from scratch.

\paragraph{Design guidance.} Choose instant decision when the task has a small, well-defined action space and latency dominates; choose looping when the task needs more computation than a single pass but does not benefit from verbalized intermediate steps. In both cases, freeze the backbone unless there is evidence that the new modules are capacity-limited, and prefer a teacher that already exhibits the target behavior so that the new modules can be trained by distillation.

\paragraph{When APT is the wrong tool.} The paradigm is deliberately narrow, and three conditions argue against it. First, when the target behavior requires knowledge the backbone does not already encode: rewiring exposes and recombines what is present, and the retention constraint deliberately prevents the new modules from overwriting the backbone, so genuinely new capabilities still need data-driven training or pretraining. Second, when the intermediate text is itself part of the product---an explanation that a user audits, or a deliberation trace that downstream tooling consumes---collapsing generation into a single step or into latent iterations removes the artifact being sold. Third, when the output space is large or compositional rather than a small action set, per-option representations and depth sampling both lose their economy. In these cases reweighting, harness adaptation, or pretraining a new architecture remains the appropriate path (Table~\ref{tab:taxonomy}); APT complements those paths rather than replacing them.

\paragraph{Serving a rewired model.} A frozen backbone also simplifies deployment: its weights are fixed across conversions, so it can be quantized and validated once. In our serving stack, FP8 weight-only quantization reduced the Spark backbone from 3.14~GiB to 1.8~GiB while leaving accuracy on 300 held-out items bit-identical (0.2100), and we require the same distributional check---held-out agreement with the unquantized model---before enabling any faster path. The looped conversion's KV footprint grows with depth (roughly 25~KB per token per depth for the looped core), which bounds the context a single 8~GB card can serve at large $T$ even when compute fits. The dominant serving failure we observed was not model size but concurrency: parallel requests multiply transient memory peaks, so the deployed stack serializes decision encoding, caps the decision process's memory fraction, and returns idle memory between requests. These operational constraints follow from the same discipline as training: change as little as possible, and verify bit-exactly where the original model must be preserved.

\section{Limitations}
Our claim is architectural rather than universal. APT cannot add knowledge that the backbone lacks; it can only expose and recombine knowledge that is already present. The two instantiations are case studies chosen to contrast in architecture; other module designs may require different training disciplines, and success on these two does not guarantee success on every graph modification. The decision head is limited to the action set $\decision$ and must be retrained if that set changes. On MMLU-Pro, a single pooled state vector---even supervised with ground-truth labels---reaches only $11.7\%\pm1.1\%$, below the $17.3\%$ training-free readout, whereas an option-aware head that scores each option's own representation reaches $19.9\%\pm1.0\%$ at comparable cost but with better calibration; the speedup over the readout is small because the backbone forward dominates both paths, so the practical gain is calibration and a trained scorer rather than a large latency reduction. The looped conversion adds inference compute per iteration and may be slower than a single pass on short tasks, so its advantage is concentrated in long-horizon or reasoning-heavy workloads. The retention constraint of Equation~\ref{eq:retention} is now measured rather than assumed: the trained recursive runs gate it on a held-out reference distribution disjoint from the training task (backbone loss before training versus looped $T{=}1$ loss after, pass if the delta stays under $0.05$ nats; the smoke run moves $4.849$ to $4.841$), and the decision head runs a readout probe before and after training that must stay bit-identical (measured maximum probability delta $0.0$). With the corrected trainer, trained depth beats the single pass at every depth on the paired GSM8K split (Figure~\ref{fig:recursive-trained}), but the result rests on 256 training items whose training loss collapses to $5\times10^{-4}$, so scale-up beyond this budget is untested; we report the training-free damped update as the zero-training fallback and the damped-learned loop as the measured default. Finally, the Jev and RLM literatures are fast-moving and include technical reports and blog posts; the taxonomy in this paper reflects the works cited here and may need revision as new variants appear.

\section{Conclusion}
Data-driven post-training reweights an existing model, and pretraining a new architecture is expensive. We propose Architectural Post-Training (APT), a post-training paradigm that replaces data-driven optimization of existing parameters with architecture design plus training of newly added modules on a frozen backbone. We instantiate and evaluate the paradigm on two case studies: an instant-decision conversion, which replaces long chain-of-thought generation with explicit action probabilities, and a looped conversion, which replaces explicit reasoning tokens with repeated latent computation. The two differ in architecture but share a single discipline---freeze the backbone, change the graph, and train only the new modules---and both preserve the world knowledge and behavioral norms of the original model while changing its function at far less data and compute than pretraining. The evaluation protocol tests the decision conversion on a public leaderboard and the looped conversion against the original model on SWE-bench Verified in time and tokens. It is designed to establish whether the paradigm generalizes across architecture designs, and to frame the choice between reweighting and architectural post-training as a choice about which object to adapt rather than a choice between more and less training.

Two questions follow naturally. The first is scale: the looped conversion is trained on 256 items and the decision conversion on a single backbone family, so whether trained depth and calibrated heads retain their advantage at larger data and model scales remains open; in the loop study the next lever was data volume rather than longer training, which overfit the available items. The second is composition: the two conversions can in principle be combined---a decision head reading the hidden states of a looped backbone---but whether latent depth improves or degrades per-option representations is unmeasured. More broadly, each new graph edit (a routing head, a memory interface, a tool-selection module) needs its own free-train operator, ceiling probe, and retention reference before any training claim is meaningful. APT should therefore be read as a recipe for generating new conversions cheaply and falsifiably---freeze, rewire, prove the zero-training operator, then train only what was added---rather than as two finished architectures.

\section*{Reproducibility statement}
The frozen backbone, the rewiring operators, and the training modules are specified in Section~\ref{sec:method}, and the experimental configurations and measurements are specified in Section~\ref{sec:setup}. Because the backbone is frozen in every rewired configuration, reproduction requires only the backbone checkpoint, the new modules, and the target task data; no pretraining run is needed. The reference implementation, module definitions, and evaluation scripts are available at the repository listed on the first page.

\bibliographystyle{plainnat}
\bibliography{ref}

\end{document}